\documentclass[11pt,a4paper]{article}

\usepackage[utf8]{inputenc}
\usepackage[T1]{fontenc}
\usepackage{amsmath,amssymb,amsfonts}
\usepackage{graphicx}
\usepackage{booktabs}
\usepackage{hyperref}
\usepackage{xcolor}
\usepackage{listings}
\lstdefinelanguage{json}{
	basicstyle=\ttfamily\small,
	string=[s]{"}{"},
	stringstyle=\color{blue},
	comment=[l]{//},
	morecomment=[s]{/*}{*/},
	literate=
	*{:}{{{\color{red}:}}}{1}
	{,}{{{\color{red},}}}{1}
	{\{}{{{\color{gray}\{}}}{1}
	{\}}{{{\color{gray}\}}}}{1}
	{[}{{{\color{gray}[}}}{1}
	{]}{{{\color{gray}]}}}{1}
}
\usepackage{float}
\usepackage{caption}
\usepackage{subcaption}
\usepackage[margin=1in]{geometry}
\usepackage{natbib}
\usepackage{algorithm}
\usepackage{algpseudocode}
\usepackage{tikz}
\usetikzlibrary{matrix,positioning,arrows.meta,calc}

\usepackage{newunicodechar}
\newunicodechar{▁}{\rule[-0.05ex]{0.45em}{0.4pt}}
\newunicodechar{Ġ}{\.{G}}

\hypersetup{
	colorlinks=true,
	linkcolor=blue,
	filecolor=magenta,
	urlcolor=cyan,
	citecolor=blue,
}

\title{Embedding Initialization from Pre-trained Language Models: \\ Procrustes-Aligned Embeddings for Improved Training}

\author{
	James Conley, David McNamee, Daniel J. Trainer, Evan Schwab, Mike Luk \\ Deloitte Consulting LLP
}

\date{}

\begin{document}
	
	\maketitle
	
	\begin{abstract}
		Large Language Models (LLMs) have grown in popularity since 2022. During this time, many different model architectures have been explored and many more models have been trained. Training these models comes with significant cost. Existing model parameters contain valuable information that is widely leveraged for fine-tuning existing models, but seldom leveraged for pretraining models with new designs, since fine-tuning typically requires keeping the model architecture fixed. Newly designed models are typically trained from a random initialization such as Xavier initialization \citep{glorot2010understanding}.
		
		Many new models reuse existing tokenizers, which transform text into a sequence of categorical features. Yet, the first linear layer (embedding layer) is typically randomly initialized, despite representing a 1:1 mapping of these tokens to a vector representation. In this paper, we explore methods for initializing an LLM's embedding layer with information from existing models and find that doing so improves model performance compared to full random initialization in a controlled single-seed comparison. We introduce a Procrustes-aligned consensus method that aligns the embedding spaces of many source models and averages them, weighted by model quality. Since practically all modern LLMs use an embedding layer, this methodology can be used to improve training for many LLMs regardless of their downstream architectures, enabling a nominal improvement in pretraining performance for new language models. Particularly for small language models where the embedding layer represents a larger portion of all model parameters.
	\end{abstract}
	
	\section{Introduction}
	
	The training of LLMs requires substantial computational resources, yet each new model typically begins from randomly initialized parameters. This approach discards the linguistic knowledge encoded in the parameters of previously trained models. Existing work on weight initialization \citep{huang2021improving} and embedding transfer \citep{saadfalcon2023embedding} show that leveraging pre-existing knowledge can accelerate training and improve final model quality.
	
	We investigate two approaches to embedding initialization: (1) \emph{direct replacement} of embeddings from a single high-quality source model, and (2) a \emph{Procrustes-aligned consensus} method, which distills knowledge from many source models into a single unified embedding space by aligning each model's embeddings into a common frame and averaging them by model quality. In a paired comparison holding data, ordering, and seed fixed, we find that the consensus method yields a small but consistent improvement in training loss and holdout perplexity compared to random initialization, and that it outperforms direct replacement from a single strong model.
	
	All source models used in this work are drawn from open-weight model families released by Google, Meta, Microsoft, Mistral, and OpenAI. A summary of the initialization strategies we compare is given in Table~\ref{tab:embedding_types}.
	
	\begin{table}[H]
		\centering
		\caption{Embedding Initialization Strategies Examined}
		\label{tab:embedding_types}
		\begin{tabular}{p{0.22\textwidth}p{0.73\textwidth}}
			\toprule
			\textbf{Initialization} & \textbf{Description} \\
			\midrule
			Procrustes Consensus (ours) & Embeddings produced by orthogonally aligning the token embeddings of 17 diverse source models into a common space and taking a quality-weighted per-token average. \\
			\midrule
			Naive Copy & Token embeddings directly transferred from the single highest-scoring source model on the Artificial Analysis Intelligence Index \citep{artificialanalysis2025index} (\texttt{google/gemma-4-31B}), matched by token string and truncated to the target model's embedding dimension. \\
			\midrule
			Random Initialization & Standard random initialization, serving as the baseline comparison. \\
			\bottomrule
		\end{tabular}
	\end{table}
	
	\section{Related Work}
	
	\subsection{Weight Initialization}
	
	The initialization of neural network weights has long been recognized as critical to successful training. \citet{glorot2010understanding} introduced Xavier initialization, which sets initial weights based on layer dimensions to maintain variance across layers. In 2020, \citet{huang2021improving} proposed a modified approach to allow training of deeper networks without the need for layer normalization or warmup.
	
	\subsection{Embedding Transfer and Reuse}
	
	Several works have explored the transfer of embeddings across models. \citet{saadfalcon2023embedding} proposed embedding recycling, which caches activations from an intermediate layer of a pretrained model and trains only the layers above it; for the best-performing baseline in their experiments (DeBERTa-v2 XL), this yields a roughly 90\% training speedup with negligible impact on accuracy. \citet{kim2024initializing} investigated why pretrained embeddings sometimes underperform random initialization in transformers, identifying that sensitivity to parameter distribution causes degradation and showing that standardizing pretrained embeddings to Xavier-like ranges substantially improves performance. This observation directly motivates the automatic scale-matching we apply when injecting embeddings (Section~\ref{sec:injecting}).
	
	\subsection{Aligning Embedding Spaces}
	
	Independently trained models embed tokens in different coordinate frames, so their embeddings cannot be meaningfully averaged without first being aligned. The orthogonal Procrustes problem \citep{schonemann1966generalized} provides the optimal orthogonal matrix transform between two matched point sets, and this tool has been used extensively to align monolingual word embedding spaces for bilingual lexicon induction and unsupervised translation \citep{smith2017offline, conneau2018word}. We apply the same machinery not across languages, but across the token embedding spaces of different LLMs that share overlapping vocabularies, in order to build a consensus embedding.
	
	\subsection{Warm-Starting and Continual Pre-training}
	
	The practice of initializing new models from existing checkpoints has been studied extensively. \citet{rothe2020leveraging} investigated warm-starting encoder-decoder models from BERT, RoBERTa, and GPT-2 checkpoints. \citet{gupta2023continual} studied effective strategies for continuing LLM pretraining, finding that learning rate warmup strategies significantly impact performance. The motivation for learning rate warmup, as introduced by \citet{goyal2017accurate} and applied to transformers by \citet{vaswani2017attention}, is similar to our motivation for scaling embeddings: large initial values can destabilize early training.
	
	\section{Methodology}
	
	\subsection{Embedding Layer Mechanics}
	
	The first layer in a language model is the embedding layer, which maps discrete tokens to continuous vector representations. Understanding its mechanics clarifies why embedding transfer is both simple and effective.
	
	Given a vocabulary of $V$ tokens, each input token is represented as a one-hot encoded vector $\mathbf{x} \in \{0,1\}^V$, where exactly one element is 1 (at position $i$ for token $i$) and all others are 0. The embedding layer is parameterized by a matrix $\mathbf{E} \in \mathbb{R}^{V \times d}$, where $d$ is the embedding dimension. The embedding for token $i$ is computed as:
	
	\begin{equation}
		\mathbf{e}_i = \mathbf{x}^\top \mathbf{E}
	\end{equation}
	
	Since $\mathbf{x}$ contains a single 1 at position $i$, this matrix multiplication simply selects the $i$-th row of $\mathbf{E}$:
	
	\begin{equation}
		\mathbf{e}_i = \mathbf{E}[i, :]
	\end{equation}
	
	\begin{figure}[H]
		\centering
		\begin{tikzpicture}[
			cell/.style={minimum width=0.55cm, minimum height=0.55cm, draw, font=\small},
			highlight/.style={fill=blue!30},
			dots/.style={minimum width=0.55cm, minimum height=0.55cm, draw=none, font=\small},
			label/.style={font=\small}
			]
			
			\node[label] at (-0.5, 0) {$\mathbf{x}^\top$};
			\matrix (onehot) [matrix of nodes, nodes={cell}, column sep=-\pgflinewidth] at (2, 0) {
				0 & 0 & |[highlight]| 1 & 0 & 0 \\
			};
			\node[label, below=0.15cm of onehot] {$1 \times V$};
			
			\node at (4.5, 0) {$\times$};
			
			\node[label] at (5.5, 0) {$\mathbf{E}$};
			\matrix (embed) [matrix of nodes, nodes={cell}, row sep=-\pgflinewidth, column sep=-\pgflinewidth] at (7.8, 0) {
				~ & ~ & ~ & ~ \\
				~ & ~ & ~ & ~ \\
				|[highlight]| ~ & |[highlight]| ~ & |[highlight]| ~ & |[highlight]| ~ \\
				~ & ~ & ~ & ~ \\
				~ & ~ & ~ & ~ \\
			};
			\node[label, below=0.15cm of embed] {$V \times d$};
			
			\node at (10.3, 0) {$=$};
			
			\node[label] at (11.3, 0) {$\mathbf{e}_i$};
			\matrix (result) [matrix of nodes, nodes={cell, highlight}, column sep=-\pgflinewidth] at (13.3, 0) {
				~ & ~ & ~ & ~ \\
			};
			\node[label, below=0.15cm of result] {$1 \times d$};
			
			\node[label, left=0.1cm of embed-3-1] {\scriptsize row $i$};
			
		\end{tikzpicture}
		\caption{The embedding lookup operation.
			The first linear layer of a language model transforms one-hot encoded tokens into vectors with a 1:1 mapping. Multiplying a one-hot vector by the embedding matrix selects the corresponding row, establishing a direct 1:1 mapping between tokens and their vector representations.}
		\label{fig:embedding_lookup}
	\end{figure}
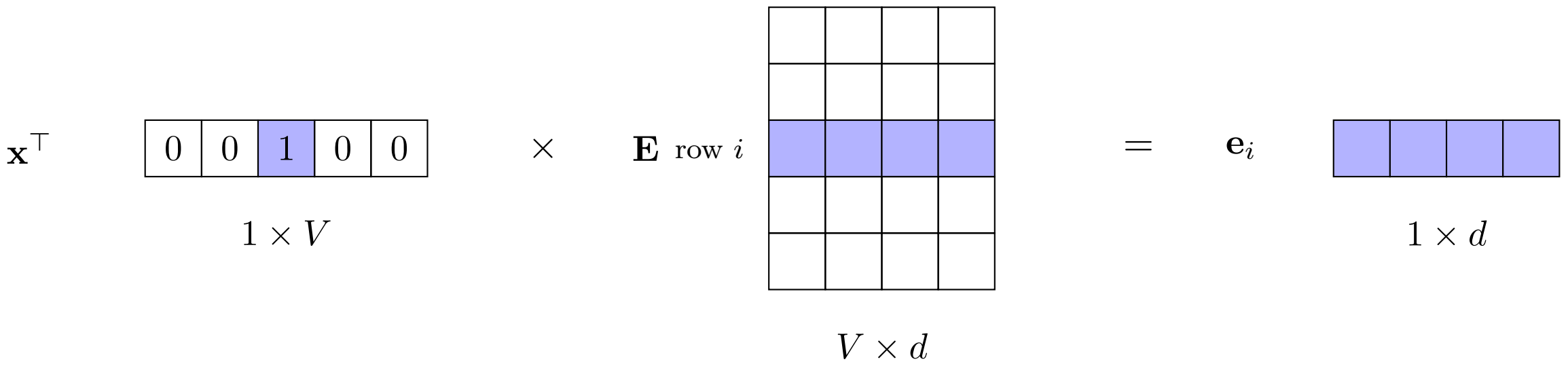
	
	This 1:1 correspondence between tokens and matrix rows means that transferring embeddings between models sharing the same tokenizer requires only copying the corresponding rows. Even when tokenizers differ, embeddings for shared tokens can be transferred directly. This property makes the embedding layer uniquely amenable to knowledge transfer compared to other network layers.
	
	We explore two methodologies for embedding initialization.
	
	\subsection{Direct Replacement (Naive Copy)}
	
	A single high-performing language model may contain significant information in its embeddings. So long as the vocabulary of the source model shares some tokens with the vocabulary of the new model, this information can be directly transferred. A fresh, randomly initialized model receives the token-level embeddings from a previously trained model. When the source model's hidden size is larger than the target's, its token embeddings are truncated to the target's embedding dimension; when smaller, they are zero-padded. Any target token that is not present in the source vocabulary keeps its original random initialization. In our experiments the source is \texttt{google/gemma-4-31B}, the highest-scoring model in our pool on the Artificial Analysis Intelligence Index \citep{artificialanalysis2025index}.
	
	\subsection{Procrustes Consensus}
	
	\subsubsection{Motivation}
	
	While direct replacement leverages a single source model, different models can provide more information. Combining many models gives information on a broader range of tokens, and potentially more information on tokens shared amongst models. However, embeddings from independently trained models live in distinct embedding spaces. To combine them, we first bring every model's embeddings into a common embedding space.
	
	\subsubsection{Source Models}
	
	Token embeddings are extracted from 17 open-weight models spanning five model families \citep{google2026gemma, meta2024llama3, microsoft2024phi4, mistral2025models, openai2025gptoss}. Each model is assigned a weight equal to its Artificial Analysis intelligence score \citep{artificialanalysis2025index}, used both to select the alignment target (the highest-scoring model) and to weight the final average. The models and their scores are listed in Table~\ref{tab:source_models}.
	
	\begin{table}[H]
		\centering
		\caption{Source models and their Artificial Analysis intelligence scores (used as averaging weights)}
		\label{tab:source_models}
		\begin{tabular}{clc}
			\toprule
			\textbf{\#} & \textbf{Model} & \textbf{Score} \\
			\midrule
			1 & \texttt{google/gemma-4-31B} (alignment target) & 39 \\
			2 & \texttt{openai/gpt-oss-120b} & 33 \\
			3 & \texttt{openai/gpt-oss-20b} & 24 \\
			4 & \texttt{mistralai/Mistral-Large-3-675B-Base-2512} & 23 \\
			5 & \texttt{mistralai/Devstral-Small-2507} & 19 \\
			6 & \texttt{mistralai/Magistral-Small-2507} & 18 \\
			7 & \texttt{meta-llama/Llama-3.1-405B} & 17 \\
			8 & \texttt{google/gemma-4-E4B} & 15 \\
			9 & \texttt{mistralai/Ministral-3-8B-Base-2512} & 15 \\
			10 & \texttt{google/gemma-4-E2B} & 12 \\
			11 & \texttt{meta-llama/Llama-3.1-70B} & 12 \\
			12 & \texttt{meta-llama/Llama-3.1-8B} & 12 \\
			13 & \texttt{mistralai/Mixtral-8x22B-v0.1} & 10 \\
			14 & \texttt{google/gemma-3-27b-pt} & 10 \\
			15 & \texttt{microsoft/phi-4} & 10 \\
			16 & \texttt{mistralai/Mixtral-8x7B-v0.1} & 8 \\
			17 & \texttt{mistralai/Mistral-7B-v0.3} & 7 \\
			\bottomrule
		\end{tabular}
	\end{table}
	
	\subsubsection{Cross-Tokenizer Token Matching}
	\label{sec:token_matching}
	
	The source models do not share a single tokenizer. They fall into two broad families: SentencePiece tokenizers (Gemma, Mistral 7B / Mixtral), where a leading space is marked with \texttt{▁} and text is stored as unicode, and byte-level BPE tokenizers (Llama-3, phi-4, Mistral ``tekken'', and gpt-oss), where every byte is remapped through GPT-2's byte-to-unicode table so a leading space becomes \texttt{Ġ}. Matching raw vocabulary strings across these families fails for any token with a leading space or non-ASCII text.
	
	We therefore normalize every model's vocabulary to a canonical \emph{surface form} before alignment: SentencePiece and byte-level markers are decoded back to plain text (\texttt{" the"}, \texttt{"é"}), and byte fragments that are not valid text are mapped to a canonical \texttt{<0xNN>} byte-form key so that byte tokens match across families without ever colliding with real text tokens. Two tokens are considered ``the same'' only when their canonical surface forms are equal. This normalization is applied at alignment time and at injection time.
	
	\subsubsection{Orthogonal Procrustes Alignment}
	
	For each source model, we identify the set of tokens it shares with the alignment target (the highest-scoring model on the Artificial Analysis Intelligence Index \citep{artificialanalysis2025index}, \texttt{google/gemma-4-31B}) matching with the normalization method above. Stacking the shared-token embeddings gives two matrices $\mathbf{S}$ (source) and $\mathbf{T}$ (target). When the source and target embedding dimensions differ, the narrower matrix is zero-padded on the right so both share a common width; after rotation the result is truncated back to the target dimension.
	
	We then solve the orthogonal Procrustes problem for the orthogonal matrix transform $\mathbf{Q}$ that best maps the source into the target embedding space.
	
	\subsubsection{Quality-Weighted Consensus}
	
	Once every source model's embeddings have been aligned into the target embedding space, we compute a per-token weighted average. The target model's own embeddings are included as-is. For each token, the average is taken only over the models that actually contain that token, with the intelligence-score weights renormalized to sum to one over that subset. This ensures that tokens present in only a few models are still averaged sensibly, and that higher-quality models contribute more to the consensus. The result is a single dictionary mapping token surface forms to consensus vectors in the target model's embedding space.
	
	\subsection{Injecting and Scaling Embeddings}
	\label{sec:injecting}
	
	The consensus embeddings (or, for the naive-copy baseline, a single model's embeddings) are injected into a freshly initialized target model by matching each target vocabulary entry to its canonical surface form. Target tokens with no match keep their random initialization. Vectors are truncated or zero-padded to the target's hidden size as needed.
	
	A recurring difficulty when reusing embeddings is scale mismatch: raw source embeddings often have a substantially different magnitude than a random initialization, and large input values destabilize early training \citep{kim2024initializing, huang2021improving}. We address this problem with automatic scale-matching: the injected rows are multiplied by a single scalar so that their mean absolute value equals that of the model's own random-initialization matrix. This places injected and untouched rows at the same activation scale while preserving the relative structure of the source embeddings.
	
	\subsection{Training with Embeddings}
	
	Once the embeddings are prepared, they are used to initialize the embedding layer of a new model, which is then trained from scratch. The target model is a standard dense decoder-only transformer of roughly 0.6B parameters (28 layers, hidden size 1024, grouped-query attention with 16 query and 8 key/value heads, SwiGLU feed-forward with intermediate size 3072, RMSNorm, rotary position embeddings, and tied input/output embeddings) over a byte-level BPE vocabulary of about 152K tokens. Because the embeddings are tied and the vocabulary is large, the embedding matrix accounts for $\sim$156M of those parameters ($\sim$26\%), making this size regime one where embedding initialization plausibly matters most. The model is trained on FineWeb-Edu \citep{penedo2024fineweb}, a high-quality educational web corpus designed for LLM pretraining.
	
	All training runs are performed with the same data, batch size, data order, and random seed; the only difference between runs is the embedding initialization. Data is packed into fixed 2048-token samples and globally shuffled. The last four source shards are reserved for a standard held-out evaluation set (10,000 samples) that is shared across every run, so the training and evaluation splits never share a document. Training is run for one epoch over roughly 12 billion tokens ($\sim$91,500 optimizer steps), which is slightly past the Chinchilla-optimal point \citep{hoffmann2022training} for this model size. Optimization uses AdamW \citep{loshchilov2019decoupled} with a Warmup-Stable-Decay (WSD) learning-rate schedule. Full hyperparameters are given in Appendix~\ref{sec:training_config}.
	
	We compare three runs:
	
	\begin{itemize}
		\item \textbf{Procrustes Consensus (ours):} the target model is initialized with the quality-weighted consensus embeddings.
		\item \textbf{Naive Copy:} the target model is initialized with \texttt{google/gemma-4-31B} embeddings directly.
		\item \textbf{Random Initialization:} standard random initialization, as a baseline.
	\end{itemize}
	
	\section{Results}
	
	\subsection{Training and Evaluation Loss}
	
\begin{figure}[H]
		\centering
		\includegraphics[width=\textwidth]{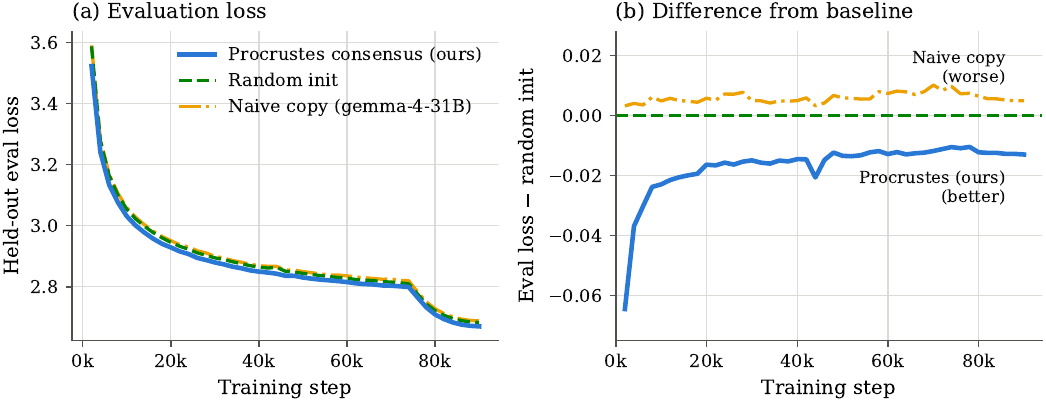}
		\caption{Held-out evaluation loss for all three runs, scored every 2,000 steps.
			(a) Absolute evaluation loss over the full one-epoch run; on this scale the three
			runs are nearly indistinguishable. (b) The same data expressed as a difference
			from the random-initialization baseline, which resolves the gap: the Procrustes
			consensus is below the baseline at every one of the 45 evaluation checkpoints,
			while the naive single-model copy is above it at every checkpoint. The step near
			76,000 in (a) is the start of the WSD learning-rate decay phase.}
		\label{fig:eval_loss}
	\end{figure}

	Both the training loss and the held-out evaluation loss were tracked throughout each run, with the evaluation set scored every 2,000 steps. Figure~\ref{fig:eval_loss} shows the evaluation loss. In this run, the Procrustes consensus initialization is ahead of the random baseline at every evaluation checkpoint. The early advantage is largest in absolute terms and narrows as training proceeds, settling at a stable margin of roughly 0.012--0.015 from about 20,000 steps onward. The naive single-model copy, by contrast tracks closer to the random baseline but scores somewhat worse than it.
	
\begin{figure}[H]
		\centering
		\includegraphics[width=\textwidth]{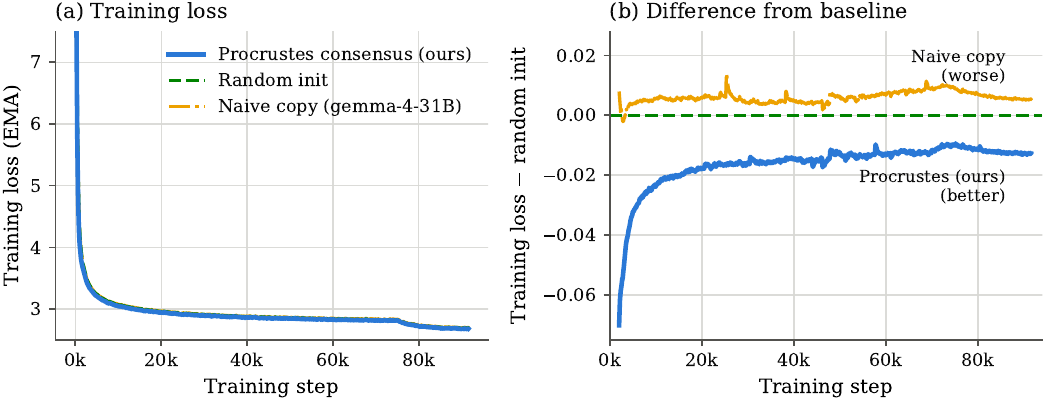}
		\caption{Training loss for all three runs, smoothed with an exponential moving
			average (span 400) over the per-step values. (a) Absolute training loss over the
			full one-epoch run. (b) The same data as a difference from the random-initialization
			baseline; the first 2,000 steps are omitted while the moving average warms up.
			As with the evaluation loss, the Procrustes consensus stays below the baseline
			throughout and the naive copy above it.}
		\label{fig:train_loss}
	\end{figure}

	The training loss, shown in Figure~\ref{fig:train_loss}, tells the same story. Because all three runs see identical data in identical order under the same seed, the per-step difference between runs is paired, and the smoothed difference is correspondingly stable. The final training-loss margins closely track the evaluation-loss margins. That the two measures agree is consistent with a difference in fit rather than a difference in generalization.

	\subsection{Final Evaluation Loss}
	
	Table~\ref{tab:results} reports the final held-out evaluation loss and perplexity at the end of the one-epoch run.
	
	\begin{table}[H]
		\centering
		\caption{Final held-out evaluation loss and perplexity (lower is better)}
		\label{tab:results}
		\begin{tabular}{lcc}
			\toprule
			\textbf{Initialization} & \textbf{Eval Loss} & \textbf{Perplexity} \\
			\midrule
			\textbf{Procrustes Consensus (ours)} & \textbf{2.6704} & \textbf{14.446} \\
			Random Initialization & 2.6835 & 14.636 \\
			Naive Copy (\texttt{gemma-4-31B}) & 2.6883 & 14.707 \\
			\bottomrule
		\end{tabular}
	\end{table}
	
	The Procrustes consensus initialization achieves the best final loss, improving on random initialization by about 1.3\% relative perplexity. All models were trained with the AdamW optimizer \citep{loshchilov2019decoupled} on the same data in the same order.

	\subsection{Replication Across Seeds}

	The comparison above holds the random seed fixed to isolate the effect of the initialization from run-to-run variation. To check that the result persist across seeds, we repeated the three-way comparison on three additional seeds (1337, 2718, and 31415). We cap these replication runs at 10,000 steps (64,000 training examples, at batch size 32 per GPU on two GPUs) rather than the full one-epoch schedule due to compute constraints. Within each seed the three runs again share data, ordering, and seed.

	\begin{figure}[H]
		\centering
		\includegraphics[width=0.9\textwidth]{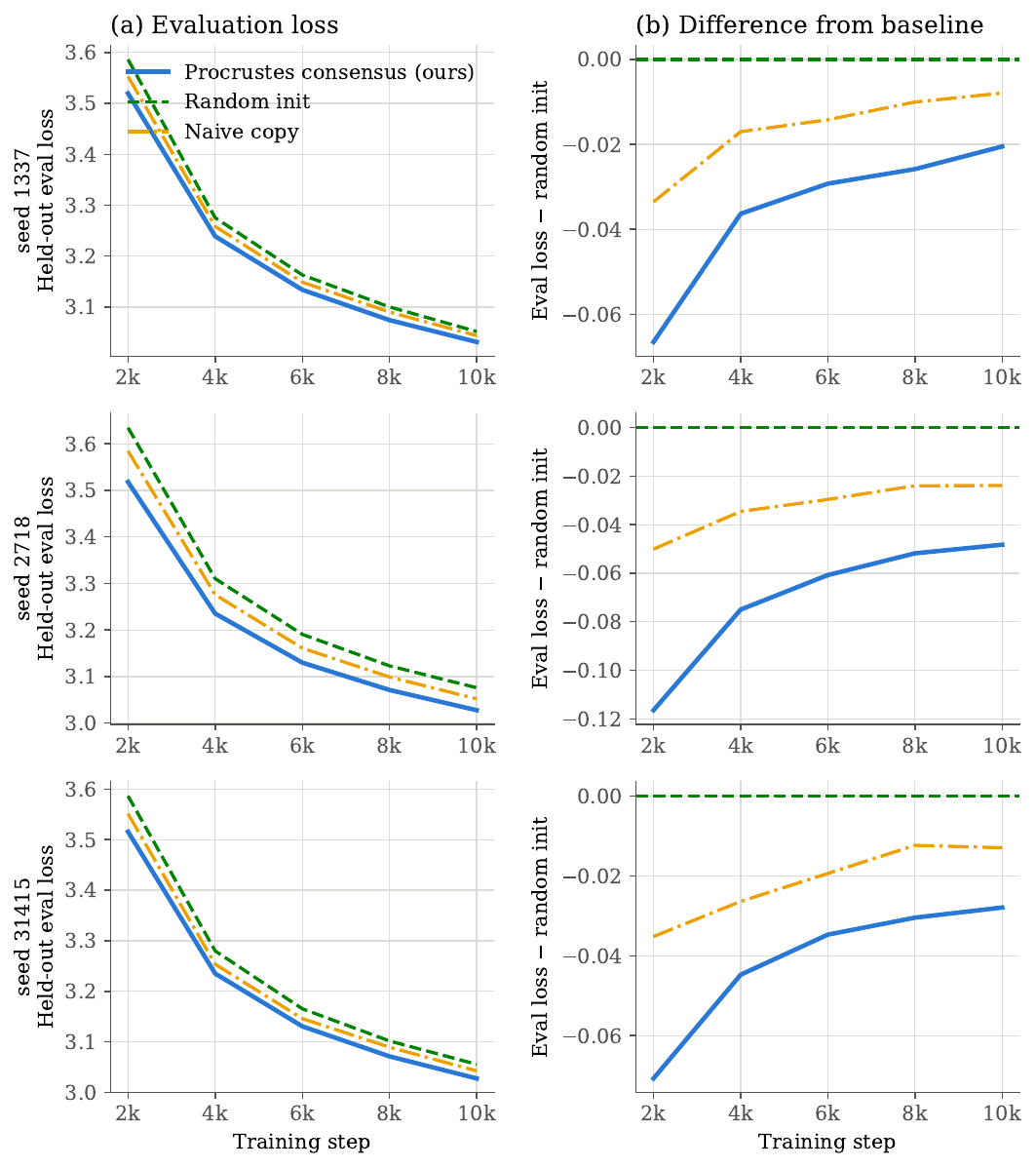}
		\caption{Held-out evaluation loss over the first 10,000 steps for three additional
			random seeds (rows), scored every 2,000 steps. (a) Absolute evaluation loss;
			(b) the same data as a difference from the random-initialization baseline. In
			every seed the Procrustes consensus (solid blue) lies below the random baseline
			at every checkpoint, and below the naive single-model copy (orange), reproducing
			the ordering seen in the main run.}
		\label{fig:eval_loss_seeds}
	\end{figure}

	Figure~\ref{fig:eval_loss_seeds} shows that the ordering is stable across seeds: in all three replications the Procrustes consensus is ahead of the random baseline at every one of the five checkpoints, and ahead of the naive copy as well. At 10,000 steps the consensus improves on random initialization by a mean of $0.032$ nats (range $0.020$--$0.048$ across seeds), corresponding to a $3.2\%$ relative reduction in perplexity; as in the main run, this early-training margin is larger than the $1.3\%$ that remains at the end of the full epoch. The naive copy also sits slightly ahead of the random baseline over this early window (mean $0.015$ nats), but by a consistently smaller margin than the consensus in every seed. Because the improvement, and the consensus-over-copy gap, reproduce across four independent seeds rather than resting on a single run, we attribute them to the initialization itself rather than to seed-level noise.

	\subsection{Discussion}
	
	The most notable result is the gap between the two reuse methods. Simply copying a single strong model's embeddings into a new model with a different tokenizer and a smaller embedding dimension yields no benefit over random initialization in our setup. The naive-copy run tracks the baseline closely and ends slightly behind it. In contrast, the Procrustes consensus, which combines 17 aligned models into a single quality-weighted representation, produces a small improvement that is consistent across every evaluation checkpoint.
	
	Because both the naive-copy and the consensus embeddings are expressed in the same (\texttt{gemma-4-31B}) space, truncated to the same dimension, and subjected to the same automatic scale-matching, the difference between them is attributable to the alignment-and-averaging step rather than to scale or coordinate-frame effects. This suggests that the benefit comes from the \emph{consensus} across many models; averaging over aligned embeddings appears to denoise the representation in a way that a single model's raw embeddings do not. We provide no theoretical guarantee for this effect, and note that the absolute improvement remains nominal, consistent with the view that embedding reuse offers a free-but-modest head start rather than a large gain.

	A limitation of the full-epoch comparison is that each condition is a single training run at a single seed. The paired design removes the largest source of run-to-run variation, since all three runs see identical data in identical order, so the differences we report are not attributable to data sampling or ordering. It does not, however, provide an estimate of the variance induced by the random initialization itself. A final margin of roughly 0.013 nats is small in absolute terms. The seed replication in Figure~\ref{fig:eval_loss_seeds} addresses this directly for the early-training regime: the ordering holds at every checkpoint across four independent seeds, which makes it unlikely that the effect is an artifact of seed-level noise. Those replication runs are nonetheless capped at 10,000 steps, so they do not confirm that the final-epoch margin itself is stable across seeds.

	These results come from a single model size, and the magnitude of the effect should be read with that in mind. The embedding layer accounts for roughly 26\% of the parameters in our $\sim$0.6B-parameter model (Table~\ref{tab:llm_config}); in larger models the embedding layer is a progressively smaller share of the total, so the same initialization advantage would be expected to account for a correspondingly smaller fraction of the model's behavior and to diminish as scale increases. Whether the effect persists at larger scale, and how quickly it decays, is not explored in this paper.

	\section{Conclusion}
	
	Embedding reuse methods allow for a nominal improvement in model performance at no additional cost during inference or training. Our proposed Procrustes consensus approach, which orthogonally aligns the embeddings of 17 open-weight source models into a common frame and averages them by model quality, shows a consistent improvement over random initialization throughout training and yields the best final loss of the methods we compared. Notably, naive single-model copying provides no measurable benefit in our setup, suggesting that the multi-model alignment and averaging is what drives the improvement. The method is training-free, has a closed-form solution, and can be applied to any new model whose tokenizer shares vocabulary with existing models.
	
	\appendix
	
	\section{Training Configuration}
	\label{sec:training_config}
	
	All three runs share the configuration shown in Table~\ref{tab:llm_config}; only the embedding initialization differs.
	
	\begin{table}[H]
		\centering
		\caption{LLM training hyperparameters}
		\label{tab:llm_config}
		\begin{tabular}{ll}
			\toprule
			\textbf{Parameter} & \textbf{Value} \\
			\midrule
			Total parameters & $\sim$0.6B \\
			\quad Embedding parameters & $\sim$156M (tied input/output, $\sim$26\% of total) \\
			\quad Non-embedding parameters & $\sim$440M \\
			Architecture & Dense decoder-only transformer \\
			Layers & 28 \\
			Hidden size & 1024 \\
			Attention & Grouped-query, 16 query / 8 key-value heads \\
			Attention head dimension & 128 (query projection is $16\times128=2048$ wide) \\
			Feed-forward & SwiGLU, intermediate size 3072 \\
			Normalization & RMSNorm, with query/key normalization \\
			Position encoding & Rotary (RoPE) \\
			Tokenizer & Byte-level BPE, vocabulary $\sim$152K \\
			Dataset & FineWeb-Edu \citep{penedo2024fineweb} \\
			Training tokens & $\sim$12B (1 epoch, $\sim$91,500 steps) \\
			Sample length & 2048 tokens \\
			Batch size & 32 per GPU (2 GPUs) \\
			Optimizer & AdamW \citep{loshchilov2019decoupled} with weight decay 0.01 \\
			Learning rate & 0.003 peak \\
			Scheduler & WSD (warmup 2\%, decay 18\%, min LR 1e-5) \\
			Embedding scaling & Auto (match random-init mean absolute value) \\
			Precision & bf16 \\
			Random seed & 42 \\
			Held-out eval set & 10,000 samples, shared across runs, scored every 2,000 steps \\
			\bottomrule
		\end{tabular}
	\end{table}
	
	\bibliographystyle{apalike}
	\bibliography{references}

@inproceedings{glorot2010understanding,
  title     = {Understanding the difficulty of training deep feedforward neural networks},
  author    = {Glorot, Xavier and Bengio, Yoshua},
  booktitle = {Proceedings of the Thirteenth International Conference on Artificial Intelligence and Statistics (AISTATS)},
  pages     = {249--256},
  year      = {2010}
}

@inproceedings{huang2021improving,
  title     = {Improving transformer optimization through better initialization},
  author    = {Huang, Xiao Shi and Perez, Felipe and Ba, Jimmy and Volkovs, Maksims},
  booktitle = {Proceedings of the 37th International Conference on Machine Learning (ICML)},
  pages     = {4475--4483},
  year      = {2020}
}

@inproceedings{saadfalcon2023embedding,
  title     = {Embedding recycling for language models},
  author    = {Saad-Falcon, Jon and Singh, Amanpreet and Soldaini, Luca and D'Arcy, Mike and Cohan, Arman and Downey, Doug},
  booktitle = {Findings of the Association for Computational Linguistics: EACL 2023},
  pages     = {1933--1953},
  year      = {2023}
}

@article{kim2024initializing,
  title   = {On initializing transformers with pre-trained embeddings},
  author  = {Kim, Ha Young and Balasubramanian, Niranjan and Kang, Byungkon},
  journal = {arXiv preprint arXiv:2407.12514},
  year    = {2024}
}

@article{schonemann1966generalized,
  title     = {A generalized solution of the orthogonal Procrustes problem},
  author    = {Sch{\"o}nemann, Peter H.},
  journal   = {Psychometrika},
  volume    = {31},
  number    = {1},
  pages     = {1--10},
  year      = {1966}
}

@inproceedings{smith2017offline,
  title     = {Offline bilingual word vectors, orthogonal transformations and the inverted softmax},
  author    = {Smith, Samuel L. and Turban, David H. P. and Hamblin, Steven and Hammerla, Nils Y.},
  booktitle = {International Conference on Learning Representations (ICLR)},
  year      = {2017}
}

@inproceedings{conneau2018word,
  title     = {Word translation without parallel data},
  author    = {Conneau, Alexis and Lample, Guillaume and Ranzato, Marc'Aurelio and Denoyer, Ludovic and J{\'e}gou, Herv{\'e}},
  booktitle = {International Conference on Learning Representations (ICLR)},
  year      = {2018}
}

@article{rothe2020leveraging,
  title   = {Leveraging pre-trained checkpoints for sequence generation tasks},
  author  = {Rothe, Sascha and Narayan, Shashi and Severyn, Aliaksei},
  journal = {Transactions of the Association for Computational Linguistics},
  volume  = {8},
  pages   = {264--280},
  year    = {2020}
}

@article{gupta2023continual,
  title   = {Continual pre-training of large language models: How to (re)warm your model?},
  author  = {Gupta, Kshitij and Th{\'e}rien, Benjamin and Ibrahim, Adam and Richter, Mats L. and Anthony, Quentin and Belilovsky, Eugene and Rish, Irina and Lesort, Timoth{\'e}e},
  journal = {arXiv preprint arXiv:2308.04014},
  year    = {2023}
}

@article{goyal2017accurate,
  title   = {Accurate, large minibatch SGD: Training ImageNet in 1 hour},
  author  = {Goyal, Priya and Doll{\'a}r, Piotr and Girshick, Ross and Noordhuis, Pieter and Wesolowski, Lukasz and Kyrola, Aapo and Tulloch, Andrew and Jia, Yangqing and He, Kaiming},
  journal = {arXiv preprint arXiv:1706.02677},
  year    = {2017}
}

@inproceedings{vaswani2017attention,
  title     = {Attention is all you need},
  author    = {Vaswani, Ashish and Shazeer, Noam and Parmar, Niki and Uszkoreit, Jakob and Jones, Llion and Gomez, Aidan N. and Kaiser, {\L}ukasz and Polosukhin, Illia},
  booktitle = {Advances in Neural Information Processing Systems (NeurIPS)},
  volume    = {30},
  year      = {2017}
}

@inproceedings{hoffmann2022training,
  title     = {Training compute-optimal large language models},
  author    = {Hoffmann, Jordan and Borgeaud, Sebastian and Mensch, Arthur and Buchatskaya, Elena and Cai, Trevor and Rutherford, Eliza and de Las Casas, Diego and Hendricks, Lisa Anne and Welbl, Johannes and Clark, Aidan and others},
  booktitle = {Advances in Neural Information Processing Systems (NeurIPS)},
  volume    = {35},
  year      = {2022}
}

@inproceedings{loshchilov2019decoupled,
  title     = {Decoupled weight decay regularization},
  author    = {Loshchilov, Ilya and Hutter, Frank},
  booktitle = {International Conference on Learning Representations (ICLR)},
  year      = {2019}
}

@inproceedings{penedo2024fineweb,
  title     = {The FineWeb datasets: Decanting the web for the finest text data at scale},
  author    = {Penedo, Guilherme and Kydl{\'i}{\v{c}}ek, Hynek and allal, Loubna Ben and Lozhkov, Anton and Mitchell, Margaret and Raffel, Colin and Von Werra, Leandro and Wolf, Thomas},
  booktitle = {Advances in Neural Information Processing Systems (NeurIPS), Datasets and Benchmarks Track},
  year      = {2024}
}

@misc{google2026gemma,
  title        = {Gemma open-weight model cards},
  author       = {{Google}},
  year         = {2026},
  note         = {Model cards for \texttt{gemma-4-31B}, \texttt{gemma-4-E4B},
                  and \texttt{gemma-4-E2B} (2026), and \texttt{gemma-3-27b-pt}
                  (2025). Gemma 3 is distributed under the Gemma Terms of Use}
}

@misc{openai2025gptoss,
  title        = {gpt-oss open-weight model cards},
  author       = {{OpenAI}},
  year         = {2025},
  note         = {Model cards for \texttt{gpt-oss-120b} and \texttt{gpt-oss-20b}.
                  Apache 2.0}
}

@misc{mistral2025models,
  title        = {Mistral AI open-weight model cards},
  author       = {{Mistral AI}},
  year         = {2025},
  note         = {Model cards for \texttt{Mistral-Large-3-675B-Base-2512},
                  \texttt{Ministral-3-8B-Base-2512}, \texttt{Devstral-Small-2507},
                  \texttt{Magistral-Small-2507}, \texttt{Mixtral-8x22B-v0.1},
                  \texttt{Mixtral-8x7B-v0.1}, and \texttt{Mistral-7B-v0.3}.
                  Releases span 2023--2025; licenses vary by model}
}

@article{meta2024llama3,
  title   = {The Llama 3 herd of models},
  author  = {Grattafiori, Aaron and others},
  journal = {arXiv preprint arXiv:2407.21783},
  year    = {2024},
  note    = {We use the \texttt{Llama-3.1-8B}, \texttt{Llama-3.1-70B}, and
             \texttt{Llama-3.1-405B} checkpoints, distributed under the
             Llama 3.1 Community License}
}

@article{microsoft2024phi4,
  title   = {Phi-4 technical report},
  author  = {Abdin, Marah and others},
  journal = {arXiv preprint arXiv:2412.08905},
  year    = {2024},
  note    = {We use the \texttt{microsoft/phi-4} checkpoint}
}

@misc{artificialanalysis2025index,
  title        = {Artificial Analysis Intelligence Index},
  author       = {{Artificial Analysis}},
  year         = {2025},
  howpublished = {\url{https://artificialanalysis.ai/}},
  note         = {Accessed 2026}
}
	
\end{document}